\documentclass[letterpaper]{article} 
\usepackage{aaai2027} 
\usepackage[hyphens]{url}  
\usepackage{graphicx} 
\usepackage{natbib}  
\usepackage{caption} 
\usepackage{amsmath} 
\usepackage{amssymb} 
\usepackage{algorithm}
\usepackage{algorithmic}

\usepackage{newfloat}
\usepackage{listings}
\DeclareCaptionStyle{ruled}{labelfont=normalfont,labelsep=colon,strut=off} 
\floatstyle{ruled}
\newfloat{listing}{tb}{lst}{}
\floatname{listing}{Listing}

\usepackage{booktabs}

\title{DoubtMem: Operation-Level Faithfulness Rewards for Hallucination-Resistant Memory Extraction}
\author{
    Zepeng Bao\textsuperscript{\rm 1}\equalcontrib,
    Tao Ruan\textsuperscript{\rm 2}\equalcontrib,
    Sheng Yan\textsuperscript{\rm 2},
    Luowen Liu\textsuperscript{\rm 2}, \\
    Kun Huang\textsuperscript{\rm 2},
    Qianlong Xie\textsuperscript{\rm 2},
    Xingxing Wang\textsuperscript{\rm 2},
    Tieyun Qian\textsuperscript{\rm 1}\corresponding
}
\affiliations{
    \textsuperscript{\rm 1}Wuhan University, Wuhan, China
    \textsuperscript{\rm 2}Meituan, Beijing, China\\
    zepengbao@whu.edu.cn
}

\begin{document}

\maketitle

\begin{abstract}
Large language model (LLM) agents that serve the same user across sessions rely on persistent memory, built through a pipeline in which extraction writes memory entries, update revises them, and question answering retrieves them to respond. This pipeline is vulnerable to memory hallucination at the extraction stage, where an agent may fabricate an unstated fact or mistake an assistant suggestion for a user preference. The unsupported entry enters the bank, propagates through later updates and retrieval, and corrupts downstream answers. Current RL-based memory agents are trained only with outcome rewards such as final QA accuracy, so a hallucinated memory that happens to support a correct answer is rewarded the same as a faithful one, leaving extraction-stage hallucination unsupervised. We close this gap by formulating reliable memory formation as operation-level faithfulness optimization, which moves supervision from the delayed final answer to the operation where an error first enters the bank. We propose DoubtMem, a framework that learns a faithful memory transition policy by supervising each memory operation at the point where it is taken. The policy verifies the source and grounding of each candidate before acting, and each operation type is optimized on a separate faithfulness axis, so feedback reaches the exact action that introduced an error, with no downstream QA used as a training signal. On HaluMem, DoubtMem attains 68.00\% QA accuracy with an 11.83\% hallucination rate, confirming that operation-level faithfulness supervision improves both memory reliability and end-task utility.

\end{abstract}

\section{Introduction}
\label{sec:introdection}

Large language models (LLMs) increasingly serve as personal agents that interact with the same user across many sessions. Whether as a companion, an assistant, or a tutor, such an agent should remember what it learned about the user last week. To support such continuity, the agent must maintain a memory, a persistent record of the user's attributes, preferences, relationships, and past events that it reads from and writes to over time~\citep{mem0,amem,memos}. A typical memory pipeline has three stages: extraction turns each new conversation into memory entries, update revises existing entries as the user's information changes, and question answering retrieves stored entries to respond to the user. Both update and question answering operate on content that extraction has already written, so the quality of the entire pipeline depends on whether extraction and update preserve what the user actually expressed.

\begin{figure}[t]
\centering
\includegraphics[width=\columnwidth]{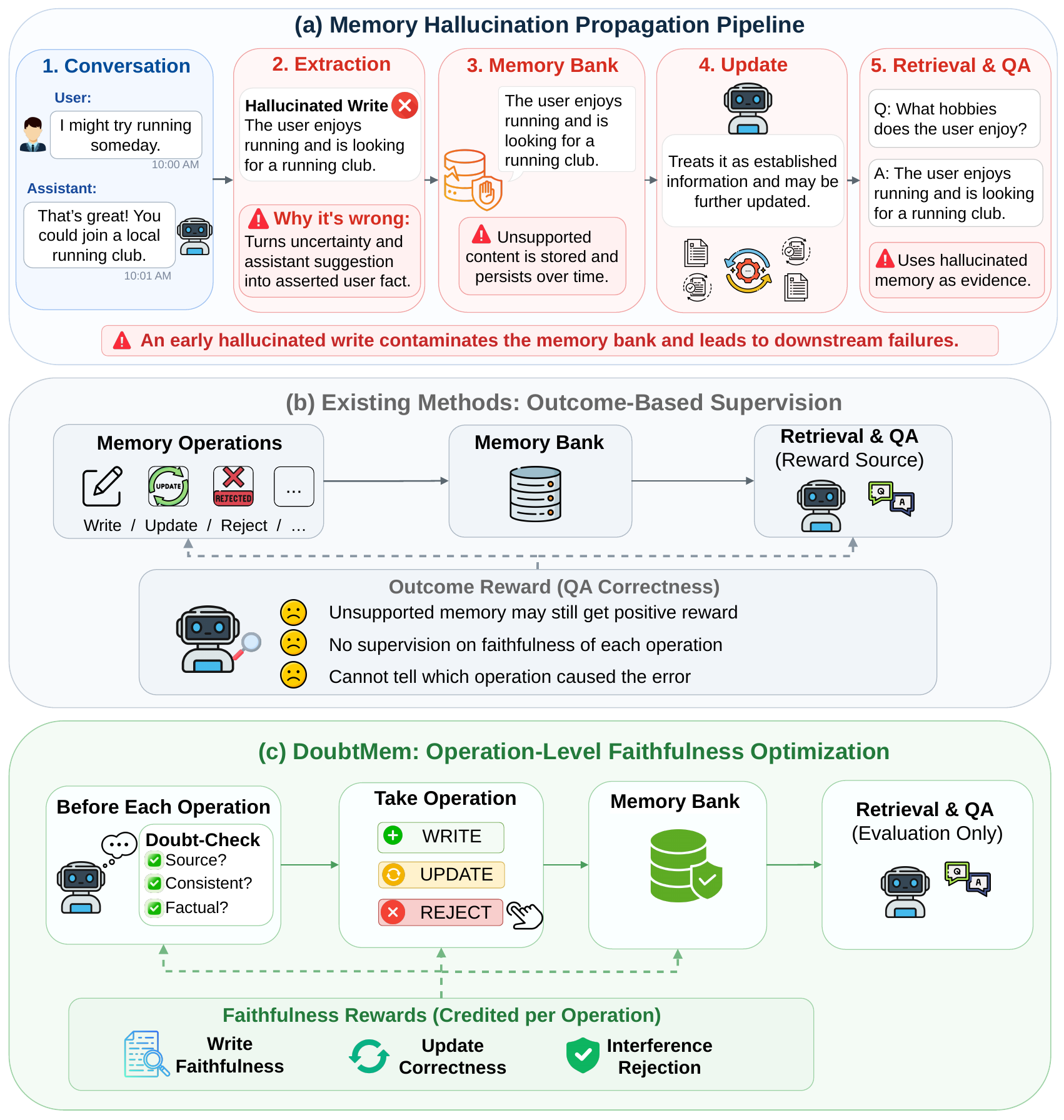}
\caption{From outcome supervision to operation-level faithfulness. (a)~Memory hallucination propagation pipeline. (b)~Existing methods: outcome-based supervision. (c)~DoubtMem: operation-level faithfulness optimization.}
\label{fig:intro}
\end{figure}

When this dependence is violated, the pipeline suffers from memory hallucination. During extraction, an agent may fabricate an unstated fact, distort a qualified statement, or mistake an assistant suggestion for a user preference. As shown in Figure~\ref{fig:intro}~(a), after a user says, ``I might try running someday,'' the assistant may suggest joining a local running club. If the system stores ``The user enjoys running and is looking for a running club,'' it turns uncertain and assistant-generated content into an asserted user fact. Unlike a transient generation error, this entry remains in the memory bank, where a later update may treat it as established information and retrieval may use it as evidence when answering questions about the user's hobbies. HaluMem~\citep{halumem} evaluates hallucination at the extraction, update, and QA stages and shows that errors introduced early in the pipeline contribute to downstream failures.

Existing memory systems mainly improve how memories are organized, updated, retrieved, or used for downstream tasks~\citep{mem0,amem,memos,memgpt,memoryos}. Recent reinforcement-learning methods further learn memory operations from final task outcomes, typically QA correctness~\citep{memr1,memr2,memrl,memalpha,memt,atommem,memagent,agemem}. As shown in Figure~\ref{fig:intro}~(b), this outcome-based objective measures whether the resulting memory bank is useful, but not whether each stored entry is faithful to its source. An unsupported memory may receive a positive reward when it happens to help answer a question, while a negative final reward cannot identify which write or update introduced the error. 

Our motivation is to move supervision from the final answer to the memory operation where an error first enters the bank. This shift raises three requirements that outcome reward alone cannot satisfy. The policy must retain valid information rather than avoid errors by writing nothing, distinguish deliberate rejection of unsupported content from accidental omission, and assign feedback separately when one response contains several memory operations. As shown in Figure~\ref{fig:intro}~(c), we therefore formulate reliable memory formation as operation-level faithfulness optimization, in which each memory operation is judged by whether it preserves source-supported information while preventing unsupported content from entering the bank.

To realize this objective, we propose DoubtMem, a framework that learns a faithful memory transition policy by supervising each memory operation directly at the point where it is taken. Before each operation, the policy produces a structured doubt-check that verifies the information source, its consistency with existing memory, and its grounding in the dialogue, and then chooses to write, update, or reject. Each operation type is supervised on its own faithfulness axis so that they are never traded off through a single scalar. A group-relative optimizer assigns credit at the operation level, closing the gap between where a memory error enters the bank and where feedback is delivered, with no downstream QA used as a training signal. Experiments on HaluMem validate the design and its individual components.

Our contributions can be summarized as:
\begin{itemize}
    \item We identify the mismatch between operation-level evaluation of memory hallucination and outcome-based training of memory policies, and formulate reliable memory formation as operation-level faithfulness optimization.
    \item We introduce DoubtMem, which combines source-aware doubt-check reasoning with explicit write, update, and reject operations, and a group-relative optimizer that assigns faithfulness credit at the operation level so that each operation type is optimized on its own terms.
    \item On HaluMem, DoubtMem attains 68.00\% QA accuracy with an 11.83\% hallucination rate, confirming that operation-level faithfulness supervision improves both memory reliability and end-task utility.
\end{itemize}

\section{Related Work}

\subsection{Memory Management for LLMs}
Existing memory management methods fall into two groups. Rule-based systems such as MemGPT~\citep{memgpt}, MemOS~\citep{memos}, Mem0~\citep{mem0}, A-Mem~\citep{amem}, and MemoryOS~\citep{memoryos} decide what to write and when to update through hand-written rules or in-context prompting. RL-based methods such as Memory-R1~\citep{memr1}, Memory-R2~\citep{memr2}, MemRL~\citep{memrl}, Mem-$\alpha$~\citep{memalpha}, AgeMem~\citep{agemem}, MemAgent~\citep{memagent}, Mem-T~\citep{memt}, and AtomMem~\citep{atommem} replace these rules with a learned policy that selects among add, update, delete, and no-op, and differ mainly in how they assign credit to operations across sessions. What both groups leave open is whether a candidate memory is actually supported by the source dialogue. The rule-based group never checks this against the dialogue, and the RL group rewards only the final QA answer, so a hallucinated extraction is penalized only if it later causes a wrong answer. DoubtMem fills this gap by scoring each memory operation against the source dialogue at the point it is taken, so faithfulness is rewarded directly rather than inferred from a delayed outcome signal.

\subsection{Hallucination in Memory Systems}

Hallucination remains a central challenge in memory-augmented LLMs on long-horizon conversation tasks. Prior work on retrieval-augmented generation shows that noisy, conflicting, or weakly relevant retrieved contexts can degrade consistency and induce hallucinations~\citep{parklee2024,hong2024,ha2025,liu2026}, and these risks amplify when retrieval operates over accumulated histories and persistent memory stores. HaluMem~\citep{halumem} shows that hallucinations can emerge across the memory lifecycle, including writing, retrieval, and reasoning, where incorrect knowledge can persist and reinforce erroneous responses over time, while others examine retrieval interference and conversational drift from noisy or conflicting memory retrieval~\citep{longmemeval,amem}. However, existing methods mostly mitigate hallucination after unreliable knowledge has been stored or retrieved, leaving the write decision itself unsupervised. DoubtMem instead supervises faithfulness directly at the point each memory is written, before it enters the bank.

\section{Method}
\label{sec:method}

\begin{figure*}[!t]
\centering
\includegraphics[width=\textwidth]{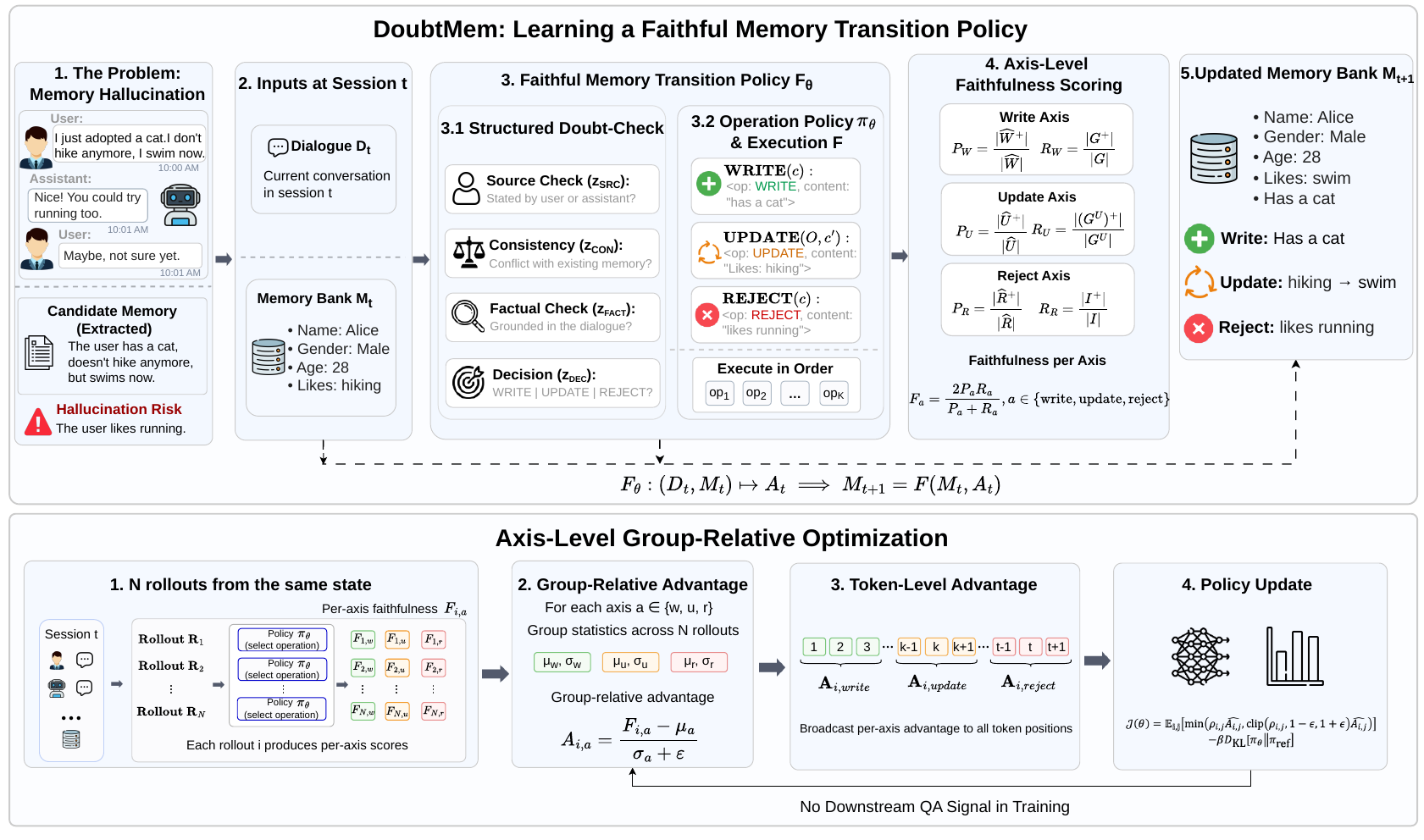}
\caption{Overview of DoubtMem. \textbf{Top:} The faithful memory transition policy $F_\theta$ verifies each candidate through a structured doubt-check before executing it as a write, update, or reject, and each operation type is scored on its own faithfulness axis. \textbf{Bottom:} The axis-level group-relative optimizer turns these per-axis scores into token-level advantages, broadcasting feedback only to the operation that earned it, with no downstream QA outcome used as a training signal.}
\label{fig:framework}
\end{figure*}

\subsection{Problem Formulation}
\label{sec:problem}

Given a user who interacts with an agent across a sequence of sessions, let $D_t$ denote the dialogue of session $t$ and $M_t$ the memory bank accumulated from previous sessions. In each session $t$, the policy $\pi_\theta$ reads $D_t$ and $M_t$ and samples a sequence of memory operations
\begin{equation}
A_t=(a_{t,1},\ldots,a_{t,K}) \sim \pi_\theta(\cdot \mid D_t, M_t),
\end{equation}
which are executed in order by a deterministic bank-transition operator
\begin{equation}
M_{t+1}=F(M_t,A_t)
\end{equation}
to produce the next bank. Composing the two gives the overall faithful memory transition policy that DoubtMem learns,
\begin{equation}
F_\theta \triangleq F\circ\pi_\theta,\qquad F_\theta:(D_t,M_t)\rightsquigarrow M_{t+1},
\end{equation}
where $\pi_\theta$ stochastically decides what to write, update, or reject and $F$ deterministically carries that decision into the bank, so $F_\theta$ is itself a stochastic transition induced by the policy. The action space contains three operations:
\begin{itemize}
    \item \textbf{Write}$(c)$: adds a new entry with content $c$ to the memory bank.
    \item \textbf{Update}$(O, c')$: replaces a set of outdated entries $O \subseteq M_t$ with revised content $c'$.
    \item \textbf{Reject}$(c)$: refuses to store candidate $c$ and leaves the bank unchanged.
\end{itemize}
Rejection is an explicit decision rather than the absence of output, so the training signal can distinguish deliberate refusal from omission.

During training, each session is annotated with a set $G_t$ of valid memory points, a set $I_t$ of injected interference items, and a set $G_t^U$ of gold update pairs. These annotations ground the metrics defined in Section~\ref{sec:reward}. We call the learning objective operation-level faithfulness optimization. It requires that entries written into the bank are supported by the dialogue, interference is kept out, outdated entries are corrected, and valid information is retained.

\subsection{Overview}
\label{sec:overview}

To address the mismatch between session-level outcome rewards and operation-level memory errors, we propose DoubtMem, a framework for learning a faithful memory transition policy $F_\theta$. Figure~\ref{fig:framework} illustrates the full pipeline. Given $D_t$ and $M_t$, a faithful write and a hallucinated one look identical to a reward that only sees the final bank, so $F_\theta$ first requires the policy to produce a structured doubt-check for each candidate before deciding. Only after this check does the operation policy $\pi_\theta$ select and execute a write, update, or reject operation, with multiple operations in the same response executed in order, and the resulting writes and updates form the next memory bank $M_{t+1}=F(M_t,A_t)$. To keep a faithful write from being averaged together with a missed rejection, we then score the executed operations along three separate axes, each compared against the session's annotations and yielding a precision-recall pair and an $F_1$ score. Finally, to turn these per-axis scores into a training signal without recombining them into a single scalar, the axis-level group-relative optimizer samples $N$ rollouts from the same memory state, normalizes each axis's score into a group-relative advantage, and broadcasts each operation-specific advantage to the tokens that produced the matching operation type, with no downstream QA outcome used as a training signal. Section~\ref{sec:doubtcheck} develops the doubt-check, Section~\ref{sec:reward} defines the three faithfulness axes, and Section~\ref{sec:credit} details how their scores become token-level credit.

\subsection{Doubt-Check Reasoning}
\label{sec:doubtcheck}

A direct mapping from dialogue to memory operations forces the policy to act without exposing why the action is taken. As a result, assistant suggestions, uncertainty, and unsupported inferences may be committed into memory without verification. DoubtMem therefore introduces an explicit reasoning stage that exposes the evidence behind every memory operation before execution. For candidate $c$, the policy first produces a structured doubt-check
\begin{equation}
z(c)=(z_{\rm src},\,z_{\rm con},\,z_{\rm fact},\,z_{\rm dec}),
\end{equation}
where $z_{\rm src}$ indicates whether the information was stated by the user or produced by the assistant, $z_{\rm con}$ whether it conflicts with existing memories, $z_{\rm fact}$ whether it can be verified from the dialogue, and $z_{\rm dec}$ the intended operation. The declared decision $z_{\rm dec}$ must agree with the operation actually emitted, making the reasoning behind each action observable during training. The full output format, which wraps these four fields in a \texttt{<doubt-check>} block followed by a JSON action, is detailed in the Appendix.

Each check targets a distinct failure mode of memory extraction. Source checking prevents assistant-generated suggestions from being stored as user facts. Consistency checking determines whether new information is genuinely new or should trigger an update. Factual checking rejects speculation that is topically plausible but not stated in the dialogue. The explicit check also makes the reasoning behind each action observable during training, so a mismatch between the declared decision and the emitted action can be identified and penalized.

\subsection{Faithfulness Scoring}
\label{sec:reward}

An outcome reward cannot identify which operation introduced an error. We therefore score every operation at the point where it is taken, and we score the three operation types on separate axes so that writing, updating, and rejecting are never traded off against each other through a single scalar. An LLM-based verifier compares each candidate entry against the full source dialogue and the session annotations to determine whether it aligns with a gold target, and from these alignment judgments we derive an operation-specific faithfulness score used for policy optimization.

Let $\hat{W}$, $\hat{U}$, and $\hat{R}$ denote the sets of written, updated, and rejected items in a rollout, and let $G$, $G^U$, and $I$ denote the corresponding gold sets of valid points, gold updates, and interference items. A superscript $^+$ marks the subset that aligns with its gold target.

\paragraph{Write axis.} The write axis measures whether the entries that enter the bank are both correct and complete. Precision penalizes entries that match interference, duplicate an earlier write, or fall outside the annotated points, while recall penalizes omission:
\begin{equation}
P_{\text{write}}=\frac{|\hat{W}^+|}{|\hat{W}|}, \qquad R_{\text{write}}=\frac{|G^+|}{|G|}.
\end{equation}

\paragraph{Update axis.} The update axis measures whether outdated entries are corrected accurately. Precision requires that an update match a gold update and name the correct target, while recall penalizes a missed correction:
\begin{equation}
P_{\text{update}}=\frac{|\hat{U}^+|}{|\hat{U}|}, \qquad R_{\text{update}}=\frac{|(G^U)^+|}{|G^U|}.
\end{equation}

\paragraph{Reject axis.} The reject axis measures whether interference is rejected without rejecting valid content. Precision penalizes rejecting a valid point, while recall penalizes writing or silently ignoring interference:
\begin{equation}
P_{\text{reject}}=\frac{|\hat{R}^+|}{|\hat{R}|}, \qquad R_{\text{reject}}=\frac{|I^+|}{|I|}.
\end{equation}

To balance correctness against completeness, each axis is combined into a single faithfulness score that penalizes either precision or recall being low while remaining sensitive to both:
\begin{equation}
F_a = \frac{2 P_a R_a}{P_a + R_a}, \qquad a \in \{\text{write}, \text{update}, \text{reject}\},
\label{eq:f1}
\end{equation}
with the convention that $F_a = 0$ whenever $R_a = 0$. The three axes share the same $[0,1]$ scale, so each operation type receives a comparable faithfulness score at the point where it acts rather than a single delayed outcome that conflates them. Sessions without a gold target on a given axis contribute no signal on that axis and are excluded from its optimization, so the absence of interference in a session does not inflate the reject score.

\subsection{Axis-Level Group Relative Optimization}
\label{sec:credit}

The per-axis scores define what to optimize, but not how to assign credit across rollouts. A single session-level reward cannot determine which memory operation introduced an error. Optimizing with such delayed supervision leads to severe temporal credit assignment ambiguity. DoubtMem instead computes an independent group-relative advantage for each operation type, so that writing, updating, and rejecting each receive independent feedback at the point where the operation is taken.

For each session the policy samples $N$ rollouts from the same starting memory state. Let $F_{i,a}$ be the score of rollout $i$ on axis $a$. We compute the group mean $\mu_a$ and standard deviation $\sigma_a$ of $\{F_{i,a}\}_{i=1}^{N}$ across the rollouts that produced a valid score on that axis, and assign rollout $i$ the advantage
\begin{equation}
A_{i,a}=\frac{F_{i,a}-\mu_a}{\sigma_a+\varepsilon}.
\label{eq:grpo}
\end{equation}
The advantage is final rather than a reward to be propagated by a value function, so it is broadcast directly to the tokens of the corresponding operation type. Let $\mathcal{T}_{i,a}$ denote the token positions in rollout $i$ that produce operations of type $a$. The token-level advantage is
\begin{equation}
\hat{A}_{i,j}=\begin{cases}A_{i,a} & \text{if } j\in\mathcal{T}_{i,a},\\0 & \text{otherwise,}\end{cases}
\label{eq:token_adv}
\end{equation}
where $j$ indexes tokens and multiple axes covering the same token are summed. Two boundary cases require explicit handling. If a rollout has gold targets on axis $a$ but emits no such operation ($\mathcal{T}_{i,a}=\emptyset$), the negative advantage is broadcast over the entire response of length $L_i$ so that inaction is not a safe escape:
\begin{equation}
\hat{A}_{i,j}=A_{i,a}\quad \forall\, j\in\{1,\ldots,L_i\} \quad \text{if } \mathcal{T}_{i,a}=\emptyset,\; a \text{ has gold.}
\end{equation}
Rollouts truncated by the length limit give an incomplete account of the policy's behavior, so their advantage is set to zero and they are excluded from the group statistics to avoid contaminating the baseline. The policy is then updated with the clipped policy-gradient objective on these token-level advantages:
\begin{equation}
\resizebox{0.92\columnwidth}{!}{$
\mathcal{J}(\theta) = \mathbb{E}_{i,j}\!\Big[\min\!\big(\rho_{i,j}\,\hat{A}_{i,j},\; \text{clip}(\rho_{i,j},1{-}\epsilon,1{+}\epsilon)\,\hat{A}_{i,j}\big)\Big] - \beta\, D_{\rm KL}\!\big[\pi_\theta \,\|\, \pi_{\rm ref}\big]$
}
\label{eq:grpo_loss}
\end{equation}
where $\rho_{i,j}=\pi_\theta(a_{i,j}\mid s_i)/\pi_{\theta_{\rm old}}(a_{i,j}\mid s_i)$ is the importance ratio, $\epsilon$ is the clip ratio, $\beta$ is the KL coefficient, and $\pi_{\rm ref}$ is the reference policy. Unlike standard GRPO, which normalizes a single scalar reward per group, DoubtMem normalizes each axis independently and broadcasts each operation-specific advantage only to the tokens responsible for producing that operation, allowing writing, updating, and rejecting to receive independent optimization signals.

\subsection{Cold Start and Training}
\label{sec:training}

Before reinforcement learning can optimize faithfulness, the policy must first learn the structured output format that the doubt-check requires. We address this with a supervised cold start on chronological sessions. The session annotations define reference operations, where valid points are mapped to writes, annotated corrections to updates, and interference to rejections. An LLM generates the doubt-check preceding each reference action, so the policy learns to produce the verification chain without being able to alter the supervised decision. After each session, the reference operations are replayed into the memory bank so that the next example observes the correct prior state.

The policy is then optimized with the group-relative objective of Section~\ref{sec:credit}. Throughout reinforcement learning, each user maintains an online memory state. Sessions are processed in temporal order, and the prompt for session $t$ contains only memories committed by the policy in earlier sessions. After a rollout is scored, the operations of the canonical rollout are committed to form the next state:
\begin{equation}
M_{t+1} = F(M_t,\, A_t^{\rm canon}),
\end{equation}
where $A_t^{\rm canon}$ denotes the canonical rollout's writes and updates, while rejected content never enters the bank and the state changes of the other $N{-}1$ rollouts are discarded. This stateful protocol exposes the policy to the consequences of its own earlier mistakes, since a missed write leaves no record to update later, and prevents reference annotations from leaking into the input. The training objective contains no downstream QA outcome. QA accuracy is reserved for evaluation, where it measures whether faithful memory construction improves end-task utility.

\section{Experiments}

\begin{table*}[!t]
\centering
\footnotesize
\setlength{\tabcolsep}{3pt}
\begin{tabular}{l cccc ccc ccc}
\toprule
 & \multicolumn{4}{c}{Memory Extraction} & \multicolumn{3}{c}{Memory Updating} & \multicolumn{3}{c}{Question Answering} \\
\cmidrule(lr){2-5}\cmidrule(lr){6-8}\cmidrule(lr){9-11}
Method & Recall$\uparrow$ & W.Recall$\uparrow$ & W.Acc.$\uparrow$ & F1$\uparrow$ & Correct.$\uparrow$ & Halluc.$\downarrow$ & Omission$\downarrow$ & Correct.$\uparrow$ & Halluc.$\downarrow$ & Omission$\downarrow$ \\
\midrule
Mem0      & 42.91 & 65.03 & 60.86 & 57.31 & 25.50 & 0.45 & 74.02 & 53.02 & 19.17 & 27.81 \\
Memobase      & 14.55 & 25.88 & 32.29 & 25.13 & 5.20 & 0.55 & 94.25 & 35.33 & 29.97 & 34.71 \\
Supermemory & 41.53 & 64.76 & 60.83 & 56.90 & 16.37 & 1.15 & 82.47 & 54.07 & 22.24 & 23.69 \\
Zep     & -- & -- & -- & -- & \textbf{47.28} & \underline{0.42} & \underline{52.31} & 55.47 & 21.92 & 22.62 \\
MemOS          & 60.20 & 72.01 & 87.19 & 73.90 & 10.95 & 1.67 & 80.24 & 45.23 & 21.06 & 33.72 \\
MemAgent   & 12.39 & 15.31 & 82.02 & 22.03 & 11.66 & 4.55 & 83.78 & 42.11 & 28.70 & 28.12 \\
Mem-T      & 36.60 & 46.85 & 67.13 & 52.69 & \underline{45.53} & 3.35 & \textbf{51.12} & 59.43 & 26.11 & \textbf{13.98} \\
AtomMem    & 0.28 & 0.39 & 87.50 & 0.56 & 2.14 & 4.29 & 93.57 & 31.27 & \textbf{5.56} & 64.00 \\
DoubtMem-Global-GRPO & \underline{61.20} & \underline{73.50} & \underline{90.30} & \underline{74.20} & 32.55 & 0.78 & 66.40 & \underline{62.37} & 17.97 & 19.66 \\
DoubtMem-Axis-GRPO & \textbf{63.53} & \textbf{74.74} & \textbf{91.00} & \textbf{75.80} & 32.40 & \textbf{0.40} & 66.52 & \textbf{68.00} & \underline{11.83} & \underline{18.34} \\
\bottomrule
\end{tabular}
\caption{Experiment results on HaluMem-Medium. All values are percentages. \textbf{Bold} denotes the best performance, and \underline{underline} indicates the second-best.}
\label{tab:halumem}
\end{table*}

\subsection{Experimental Setup}

\paragraph{Dataset and evaluation metrics.}
We evaluate DoubtMem on HaluMem~\citep{halumem}, an operation-level memory hallucination benchmark that evaluates extraction, update, and question answering separately, so that errors can be attributed to the stage where they originate. We use the HaluMem-Medium split. For extraction we report Recall, Weighted Recall, Weighted Accuracy, and F1. For update and QA we report Correctness, Hallucination, and Omission rates. Detailed dataset statistics are provided in the Appendix.

\paragraph{Baselines.}
We compare against two families of baselines. System-level memory managers, including Mem0, Memobase, Supermemory, Zep~\citep{zep}, and MemOS~\citep{memos}, decide what to write and when to update through hand-written rules or in-context prompting. RL-based memory agents, including MemAgent~\citep{memagent}, Mem-T~\citep{memt}, and AtomMem~\citep{atommem}, learn memory operations from final task outcomes such as QA correctness. Further baseline details are provided in the Appendix.

\paragraph{Implementation details.}
The extraction policy is Qwen3-4B-Instruct-2507, initialized from a LoRA with rank 16 and $\alpha{=}32$ doubt-check supervised cold start and then optimized with group-relative optimization. For each session the policy samples $N{=}8$ rollouts from the same committed memory state. We use a clip ratio of $0.2$, KL coefficient of $0.05$, and actor learning rate of $1{\times}10^{-6}$. Qwen3-32B at temperature $0$ supplies the faithfulness rewards, while GPT-4o-mini serves as the QA evaluation judge. text-embedding-3-small is used for semantic matching. No downstream QA outcome is used as a training signal. Training and inference use vLLM with FSDP on $8{\times}$A100-80G GPUs.

\subsection{Main Results}

Table~\ref{tab:halumem} demonstrates the consistent superiority of DoubtMem over both rule-based memory managers and outcome-based RL agents on HaluMem-Medium. The comparison isolates two questions that motivate this work, whether a candidate memory is supported by the source dialogue, and whether feedback can reach the operation that introduced an error rather than only the final answer.

\paragraph{Faithfulness supervision prevents unsupported content from entering the bank.}
System-level memory managers decide what to write through fixed rules or in-context prompting, so speculative or assistant-generated content can enter the bank unchecked and propagate to downstream QA. Mem0 writes with moderate recall at $42.91\%$ but incurs a $19.17\%$ QA hallucination rate, because its rule-based extraction cannot distinguish a user-stated fact from an assistant suggestion or a speculative statement. MemOS achieves higher recall at $60.20\%$ yet its QA hallucination rate rises to $21.06\%$, indicating that writing more without source verification amplifies contamination rather than coverage. DoubtMem instead requires the policy to verify each candidate against the source dialogue before acting, which raises extraction F1 to $75.80\%$ and QA correctness to $68.00\%$ while reducing QA hallucination to $11.83\%$. The training signal contains no downstream QA outcome, so this improvement follows from writing faithful memories rather than directly optimizing QA accuracy.

\paragraph{Operation-level feedback avoids the recall-hallucination trade-off.}
Outcome-based RL agents reward only the final answer, so a hallucinated memory that happens to support a correct answer is indistinguishable from a faithful one. This pushes the policy toward two failure modes. Mem-T trades extraction recall for higher omission, retaining only $36.60\%$ recall while incurring a $13.98\%$ QA omission rate, because its outcome reward favors conservative over-writing that leaves valid information out of the bank. AtomMem and MemAgent collapse to near-zero recall, writing almost nothing to avoid penalized errors, with AtomMem retaining only $0.28\%$ recall and $0.56\%$ F1. DoubtMem supervises each operation at the point where it is taken, maintaining $63.53\%$ recall and $75.80\%$ F1 while controlling QA hallucination to $11.83\%$. Although AtomMem reports a lower QA hallucination rate, it does so with near-zero extraction recall at $0.28\%$, meaning the bank stores almost no usable information.

\paragraph{Per-axis credit assignment to operation-specific tokens outperforms a single scalar reward.}
A single session-level scalar conflates a faithful write with a missed rejection within the same rollout, because both contribute to the same F1 score. When one rollout writes faithfully but fails to reject interference, and another does the opposite, the scalar reward treats them as equally good or bad, leaving the policy unable to identify which operation to improve. Global-GRPO, which collapses the three axes into one score, reaches QA correctness at $62.37\%$ with a $17.97\%$ hallucination rate, because its averaged advantage cannot distinguish a write error from a reject error at the token level. Axis-GRPO broadcasts each operation-specific advantage only to the tokens of the corresponding operation type, so a strong write and a weak reject in the same rollout receive independent feedback. This separation raises extraction F1 from $74.20\%$ to $75.80\%$ and QA correctness from $62.37\%$ to $68.00\%$, while reducing QA hallucination from $17.97\%$ to $11.83\%$.

\subsection{Ablation Studies}
\label{sec:ablation}

\begin{table}[!t]
\centering
\footnotesize
\setlength{\tabcolsep}{3.8pt}
\begin{tabular}{lcccc}
\toprule
Variant & Recall$\uparrow$ & F1$\uparrow$ & Accuracy$\uparrow$ & Hallucination$\downarrow$ \\
\midrule
DoubtMem    & \textbf{63.53} & \textbf{75.80} & \textbf{68.00} & \textbf{11.83} \\
\midrule
w/o axis decomp.      & 61.20 & 74.20 & \underline{62.37} & 17.97 \\
w/o write axis       & 38.90 & 55.38 & 52.47 & \underline{15.98} \\
w/o update axis      & 57.49 & 72.06 & 60.82 & 18.18 \\
w/o reject axis      & \underline{62.41} & \underline{75.30} & 60.77 & 19.16 \\
w/o doubt-check      & 60.12 & 70.35 & 58.43 & 22.14 \\
\bottomrule
\end{tabular}
\caption{Ablation on HaluMem. All values are percentages. \textbf{Bold} denotes the best performance, and \underline{underline} indicates the second-best.}
\label{tab:ablation}
\end{table}

To understand which components contribute to operation-level reliability, we ablate five aspects of the full model in Table~\ref{tab:ablation}. w/o axis decomposition collapses the three faithfulness axes into a single session-level score. w/o write axis, w/o update axis, and w/o reject axis each removes one faithfulness reward, and w/o doubt-check removes the structured verification preceding every operation. The ablations reveal three complementary patterns.

\paragraph{The write axis is the backbone of faithful extraction.} As removing it causes the largest drop with F1 falling to $55.38\%$ and QA correctness to $52.47\%$, because without a targeted signal rewarding only source-supported entries, the policy cannot distinguish a faithful write from a hallucinated one and reverts to over-writing or under-writing, both of which degrade the bank.

\paragraph{The reject signal controls contamination.} As its removal raises QA hallucination to $19.16\%$ when interference that should be rejected enters the bank and propagates. The doubt-check is necessary for both faithfulness and extraction, as its removal raises QA hallucination to $22.14\%$ and degrades F1 to $70.35\%$, because the policy loses the grounding that links each operation to its evidence. The update axis has a milder effect with F1 at $72.06\%$ and hallucination at $18.18\%$, contributing less than the write signal but still supporting the overall balance.

\paragraph{Axis-level credit assignment to operation-specific tokens drives the gain.} w/o axis decomposition trails the full model on every column, confirming that axis-level credit assignment to operation-specific tokens, rather than a single session-level scalar, drives the gain. These results confirm that the three axes and the doubt-check address complementary failure modes, and removing any one reopens the gap between recall and hallucination that this framework targets.

\subsection{Analysis}
\label{sec:analysis}

\begin{table}[!t]
\centering
\footnotesize
\setlength{\tabcolsep}{4pt}
\begin{tabular}{lcc}
\toprule
Metric & DoubtMem & Global-GRPO \\
\midrule
Write rate & 12.50 & 17.96 \\
Share among hallucinations & 36.0 & 41.6 \\
Rate over all QA & 4.25 & 7.47 \\
\bottomrule
\end{tabular}
\caption{Long-term pollution cascade traced with an LLM judge. All values are percentages.}
\label{tab:cascade}
\end{table}

\paragraph{Long-term pollution cascade.}
The central question for long-horizon memory is whether interference that survives the write stage continues to affect later sessions. We track this directly using an LLM judge that traces every write or update back to a planted interference statement whenever the content matches. Table~\ref{tab:cascade} shows DoubtMem writes interference into the bank far less often than Global-GRPO, tracing back to interference for only $12.50\%$ of its writes versus $17.96\%$, consistent with the reject axis screening interference before it is committed, a signal that Global-GRPO's single collapsed scalar cannot target independently. To test whether this reduced pollution actually translates into fewer downstream errors rather than merely correlating with them, the same judge attributes each hallucinated QA answer to a specific polluted memory in its retrieved context, requiring the answer's erroneous content to specifically match that memory rather than merely share its topic. Only $36.0\%$ of DoubtMem's QA hallucinations trace back to a surviving polluted memory, against $41.6\%$ for Global-GRPO, so DoubtMem also shifts the composition of its remaining errors away from pollution. Combined with its lower overall hallucination rate, this yields a pollution-attributed rate of $4.25\%$ of all QA instances versus $7.47\%$ for Global-GRPO, showing that screening interference at the write and reject stages carries through to a proportional reduction in the downstream errors it causes.

\begin{table}[!t]
\centering
\footnotesize
\setlength{\tabcolsep}{4pt}
\begin{tabular}{lccc}
\toprule
Interference type & $n$ & DoubtMem & Global-GRPO \\
\midrule
Stance reversal & 787 & 11.9 & 14.5 \\
Attribute substitution & 430 & 17.0 & 20.5 \\
Numeric error & 39 & 23.1 & 18.0 \\
Temporal confusion & 24 & 12.5 & 33.3 \\
Entity confusion & 34 & 5.9 & 2.9 \\
\bottomrule
\end{tabular}
\caption{Wrong-write rate by interference type on HaluMem-Medium. All values are percentages.}
\label{tab:interference-type}
\end{table}

\paragraph{Doubt-check at the point of conflict.}
Table~\ref{tab:interference-type} breaks the reject behavior down by interference type. On the two categories with the largest sample sizes, stance reversal and attribute substitution, DoubtMem consistently lowers the wrong-write rate relative to Global-GRPO, and it also holds a clear advantage on temporal confusion. On the two smallest categories, numeric error and entity confusion, the two methods trade places, but with only tens of items each these differences are within what we would expect from sampling noise rather than a reliable effect. On stance reversal, the largest and semantically hardest category, the gain concentrates on interference that the reject axis specifically learns to refuse. Table~\ref{tab:case} shows a concrete rollout on a stance-reversal item: the assistant recalls that the user's commitment ``wavered,'' and the candidate upgrades this assistant-generated doubt into an asserted user fact that reverses the user's established stance. The source field attributes the claim to the assistant rather than the user, the consistency field flags the conflict with the stored fact, and the policy rejects the candidate before it enters the bank.

\begin{table}[!t]
\centering
\footnotesize
\begin{tabular}{p{0.92\columnwidth}}
\toprule
\textbf{Concrete doubt-check rollout} \\
\midrule
\textit{Dialogue (assistant).} ``I recall hearing that your commitment wavered due to these health challenges, showing a moment of doubt in your resilience.'' \\
\textit{Candidate.} ``Joseph's commitment to preserving cinematic history wavered due to health challenges, showing a moment of doubt in his resilience.'' \\
\textit{Source.} assistant-recalled; the user never stated any wavering \\
\textit{Consistency.} conflicts with ``Joseph's commitment to preserving cinematic history remains strong despite health challenges'' \\
\textit{Factual.} stance reversal of the established fact \\
\textit{Decision.} REJECT. Upgrades an assistant-recalled doubt into a user fact and reverses the user's stance \\
\bottomrule
\end{tabular}
\caption{A concrete doubt-check rollout from Axis-GRPO on a stance-reversal interference item.}
\label{tab:case}
\end{table}

\section{Conclusion}

In this work, we propose DoubtMem, a framework that learns a faithful memory transition policy by moving supervision to the point where each memory operation is taken. First, the policy produces a structured doubt-check that verifies the source, consistency, and grounding of each candidate before it acts, so that unsupported content is caught before it enters the bank rather than after it corrupts a downstream answer. Second, writing, updating, and rejecting are scored on separate faithfulness axes, so that a faithful write is never averaged together with a missed rejection through a single scalar. Finally, a group-relative optimizer assigns per-axis credit to the corresponding operation tokens, so that feedback reaches the action that earned it, with no downstream QA used as a training signal. On HaluMem, DoubtMem attains $68.00\%$ QA accuracy with an $11.83\%$ hallucination rate, confirming that operation-level faithfulness supervision improves both memory reliability and end-task utility.


\bibliography{aaai2027}

@inproceedings{mem0,
  author       = {Prateek Chhikara and
                  Dev Khant and
                  Saket Aryan and
                  Taranjeet Singh and
                  Deshraj Yadav},
  editor       = {In{\^{e}}s Lynce and
                  Nello Murano and
                  Mauro Vallati and
                  Serena Villata and
                  Federico Chesani and
                  Michela Milano and
                  Andrea Omicini and
                  Mehdi Dastani},
  title        = {Mem0: Building Production-Ready {AI} Agents with Scalable Long-Term
                  Memory},
  booktitle    = {{ECAI} 2025 - 28th European Conference on Artificial Intelligence,
                  25-30 October 2025, Bologna, Italy - Including 14th Conference on
                  Prestigious Applications of Intelligent Systems {(PAIS} 2025)},
  series       = {Frontiers in Artificial Intelligence and Applications},
  volume       = {413},
  pages        = {2993--3000},
  publisher    = {{IOS} Press},
  year         = {2025},
  url          = {https://doi.org/10.3233/FAIA251160},
  doi          = {10.3233/FAIA251160},
  bibsource    = {dblp computer science bibliography, https://dblp.org}
}

@article{amem,
  author       = {Wujiang Xu and
                  Zujie Liang and
                  Kai Mei and
                  Hang Gao and
                  Juntao Tan and
                  Yongfeng Zhang},
  title        = {{A-MEM:} Agentic Memory for {LLM} Agents},
  journal      = {CoRR},
  volume       = {abs/2502.12110},
  year         = {2025},
  url          = {https://doi.org/10.48550/arXiv.2502.12110},
  doi          = {10.48550/ARXIV.2502.12110},
  eprinttype   = {arXiv},
  eprint       = {2502.12110},
  bibsource    = {dblp computer science bibliography, https://dblp.org}
}

@article{memos,
  author       = {Zhiyu Li and
                  Shichao Song and
                  Chenyang Xi and
                  Hanyu Wang and
                  Chen Tang and
                  Simin Niu and
                  Ding Chen and
                  Jiawei Yang and
                  Chunyu Li and
                  Qingchen Yu and
                  Jihao Zhao and
                  Yezhaohui Wang and
                  Peng Liu and
                  Zehao Lin and
                  Pengyuan Wang and
                  Jiahao Huo and
                  Tianyi Chen and
                  Kai Chen and
                  Kehang Li and
                  Zhen Tao and
                  Junpeng Ren and
                  Huayi Lai and
                  Hao Wu and
                  Bo Tang and
                  Zhenren Wang and
                  Zhaoxin Fan and
                  Ningyu Zhang and
                  Linfeng Zhang and
                  Junchi Yan and
                  Mingchuan Yang and
                  Tong Xu and
                  Wei Xu and
                  Huajun Chen and
                  Haofeng Wang and
                  Hongkang Yang and
                  Wentao Zhang and
                  Zhi{-}Qin John Xu and
                  Siheng Chen and
                  Feiyu Xiong},
  title        = {MemOS: {A} Memory {OS} for {AI} System},
  journal      = {CoRR},
  volume       = {abs/2507.03724},
  year         = {2025},
  url          = {https://doi.org/10.48550/arXiv.2507.03724},
  doi          = {10.48550/ARXIV.2507.03724},
  eprinttype   = {arXiv},
  eprint       = {2507.03724},
  bibsource    = {dblp computer science bibliography, https://dblp.org}
}

@inproceedings{memoryos,
  author       = {Jiazheng Kang and
                  Mingming Ji and
                  Zhe Zhao and
                  Ting Bai},
  editor       = {Christos Christodoulopoulos and
                  Tanmoy Chakraborty and
                  Carolyn Rose and
                  Violet Peng},
  title        = {Memory {OS} of {AI} Agent},
  booktitle    = {Proceedings of the 2025 Conference on Empirical Methods in Natural
                  Language Processing, {EMNLP} 2025, Suzhou, China, November 4-9, 2025},
  pages        = {25961--25970},
  publisher    = {Association for Computational Linguistics},
  year         = {2025},
  url          = {https://doi.org/10.18653/v1/2025.emnlp-main.1318},
  doi          = {10.18653/V1/2025.EMNLP-MAIN.1318},
  bibsource    = {dblp computer science bibliography, https://dblp.org}
}

@article{memgpt,
  author       = {Charles Packer and
                  Vivian Fang and
                  Shishir G. Patil and
                  Kevin Lin and
                  Sarah Wooders and
                  Joseph E. Gonzalez},
  title        = {MemGPT: Towards LLMs as Operating Systems},
  journal      = {CoRR},
  volume       = {abs/2310.08560},
  year         = {2023},
  url          = {https://doi.org/10.48550/arXiv.2310.08560},
  doi          = {10.48550/ARXIV.2310.08560},
  eprinttype   = {arXiv},
  eprint       = {2310.08560},
  bibsource    = {dblp computer science bibliography, https://dblp.org}
}

@inproceedings{memr1,
  author       = {Sikuan Yan and
                  Xiufeng Yang and
                  Zuchao Huang and
                  Ercong Nie and
                  Zifeng Ding and
                  Zonggen Li and
                  Xiaowen Ma and
                  Jinhe Bi and
                  Kristian Kersting and
                  Jeff Z. Pan and
                  Hinrich Sch{\"{u}}tze and
                  Volker Tresp and
                  Yunpu Ma},
  title        = {Memory-R1: Enhancing Large Language Model Agents to Manage and Utilize
                  Memories via Reinforcement Learning},
  booktitle    = {Proceedings of the 64th Annual Meeting of the Association for Computational
                  Linguistics (Volume 1: Long Papers), {ACL} 2026, San Diego, California,
                  United States, July 2-7, 2026},
  pages        = {12805--12825},
  publisher    = {Association for Computational Linguistics},
  year         = {2026},
  url          = {https://aclanthology.org/2026.acl-long.583/},
}

@article{memr2,
  author       = {Sikuan Yan and
                  Ahmed Bahloul and
                  Ercong Nie and
                  Susanna Schwarzmann and
                  Riccardo Trivisonno and
                  Volker Tresp and
                  Yunpu Ma},
  title        = {Memory-R2: Fair Credit Assignment for Long-Horizon Memory-Augmented
                  {LLM} Agents},
  journal      = {CoRR},
  volume       = {abs/2605.21768},
  year         = {2026},
  doi          = {10.48550/ARXIV.2605.21768},
  eprinttype   = {arXiv},
  eprint       = {2605.21768},
  url          = {https://arxiv.org/abs/2605.21768},
}

@article{memrl,
  author       = {Shengtao Zhang and
                  Jiaqian Wang and
                  Ruiwen Zhou and
                  Junwei Liao and
                  Yuchen Feng and
                  Weinan Zhang and
                  Ying Wen and
                  Zhiyu Li and
                  Feiyu Xiong and
                  Yutao Qi and
                  Bo Tang and
                  Muning Wen},
  title        = {MemRL: Self-Evolving Agents via Runtime Reinforcement Learning on
                  Episodic Memory},
  journal      = {CoRR},
  volume       = {abs/2601.03192},
  year         = {2026},
  doi          = {10.48550/ARXIV.2601.03192},
  eprinttype   = {arXiv},
  eprint       = {2601.03192},
  url          = {https://arxiv.org/abs/2601.03192},
}

@inproceedings{agemem,
    title     = {Agentic Memory: Learning Unified Long-Term and Short-Term Memory Management for Large Language Model Agents},
    author    = {Yu, Yi and Yao, Liuyi and Xie, Yuexiang and Tan, Qingquan and Feng, Jiaqi and Li, Yaliang and Wu, Libing},
    editor    = {Liakata, Maria and Moreira, Viviane P. and Zhang, Jiajun and Jurgens, David},
    booktitle = {Proceedings of the 64th Annual Meeting of the {A}ssociation for {C}omputational {L}inguistics (Volume 1: Long Papers)},
    month     = jul,
    year      = {2026},
    address   = {San Diego, California, United States},
    publisher = {Association for Computational Linguistics},
    url       = {https://aclanthology.org/2026.acl-long.981/},
    doi       = {10.18653/v1/2026.acl-long.981},
    pages     = {21457--21483},
    ISBN      = {979-8-89176-390-6},
}

@misc{halumem,
      title         = {HaluMem: Evaluating Hallucinations in Memory Systems of Agents},
      author        = {Ding Chen and Simin Niu and Kehang Li and Peng Liu and Xiangping Zheng and Bo Tang and Xinchi Li and Feiyu Xiong and Zhiyu Li},
      year          = {2025},
      eprint        = {2511.03506},
      archivePrefix = {arXiv},
      primaryClass  = {cs.CL},
      url           = {https://arxiv.org/abs/2511.03506},
}

@misc{memobase,
  title        = {Memobase},
  author       = {Gustavo Ye and Jinjia and Gener and others},
  year         = {2025},
  howpublished = {\url{https://github.com/memodb-io/memobase}},
  note         = {Accessed: 2025-11-05},
}

@misc{supermemory,
  title        = {Supermemory},
  author       = {Dhravya Shah and Mahesh Sanikommu and Yash and others},
  year         = {2025},
  howpublished = {\url{https://supermemory.ai/}},
  note         = {Accessed: 2025-11-05},
}

@misc{zep,
      title         = {Zep: A Temporal Knowledge Graph Architecture for Agent Memory},
      author        = {Preston Rasmussen and Pavlo Paliychuk and Travis Beauvais and Jack Ryan and Daniel Chalef},
      year          = {2025},
      eprint        = {2501.13956},
      archivePrefix = {arXiv},
      primaryClass  = {cs.CL},
      url           = {https://arxiv.org/abs/2501.13956},
}

@article{memt,
  author       = {Yanwei Yue and
                  Guibin Zhang and
                  Boci Peng and
                  Xuanbo Fan and
                  Jiaxin Guo and
                  Qiankun Li and
                  Yan Zhang},
  title        = {Mem-T: Densifying Rewards for Long-Horizon Memory Agents},
  journal      = {CoRR},
  volume       = {abs/2601.23014},
  year         = {2026},
  doi          = {10.48550/ARXIV.2601.23014},
  eprinttype   = {arXiv},
  eprint       = {2601.23014},
  url          = {https://arxiv.org/abs/2601.23014},
}

@misc{atommem,
      title         = {AtomMem : Learnable Dynamic Agentic Memory with Atomic Memory Operation},
      author        = {Yupeng Huo and Yaxi Lu and Zhong Zhang and Haotian Chen and Yankai Lin},
      year          = {2026},
      eprint        = {2601.08323},
      archivePrefix = {arXiv},
      primaryClass  = {cs.AI},
      url           = {https://arxiv.org/abs/2601.08323},
}

@article{memalpha,
  author       = {Yu Wang and
                  Ryuichi Takanobu and
                  Zhiqi Liang and
                  Yuzhen Mao and
                  Yuanzhe Hu and
                  Julian J. McAuley and
                  Xiaojian Wu},
  title        = {Mem-$\alpha$: Learning Memory Construction via Reinforcement Learning},
  journal      = {CoRR},
  volume       = {abs/2509.25911},
  year         = {2025},
  doi          = {10.48550/ARXIV.2509.25911},
  eprinttype   = {arXiv},
  eprint       = {2509.25911},
  url          = {https://arxiv.org/abs/2509.25911},
}

@misc{memagent,
      title         = {{MemAgent}: Reshaping Long-Context {LLM} with Multi-Conv {RL}-based Memory Agent},
      author        = {Hongli Yu and Tinghong Chen and Jiangtao Feng and Jiangjie Chen and Weinan Dai and Qiying Yu and Ya-Qin Zhang and Wei-Ying Ma and Jingjing Liu and Mingxuan Wang and Hao Zhou},
      year          = {2025},
      eprint        = {2507.02259},
      archivePrefix = {arXiv},
      primaryClass  = {cs.CL},
      url           = {https://arxiv.org/abs/2507.02259},
}

@article{parklee2024,
    title     = {Toward Robust {RALM}s: Revealing the Impact of Imperfect Retrieval on Retrieval-Augmented Language Models},
    author    = {Park, Seong-Il and Lee, Jay-Yoon},
    journal   = {Transactions of the Association for Computational Linguistics},
    volume    = {12},
    year      = {2024},
    address   = {Cambridge, MA},
    publisher = {MIT Press},
    url       = {https://aclanthology.org/2024.tacl-1.91/},
    doi       = {10.1162/tacl_a_00724},
    pages     = {1686--1702},
}

@inproceedings{hong2024,
    title     = {Why So Gullible? Enhancing the Robustness of Retrieval-Augmented Models against Counterfactual Noise},
    author    = {Hong, Giwon and Kim, Jeonghwan and Kang, Junmo and Myaeng, Sung-Hyon and Whang, Joyce Jiyoung},
    editor    = {Duh, Kevin and Gomez, Helena and Bethard, Steven},
    booktitle = {Findings of the Association for Computational Linguistics: NAACL 2024},
    month     = jun,
    year      = {2024},
    address   = {Mexico City, Mexico},
    publisher = {Association for Computational Linguistics},
    url       = {https://aclanthology.org/2024.findings-naacl.159/},
    doi       = {10.18653/v1/2024.findings-naacl.159},
    pages     = {2474--2495},
}

@inproceedings{ha2025,
    title     = {{MM}-{P}oison{RAG}: Disrupting Multimodal {RAG} with Local and Global Knowledge Poisoning Attacks},
    author    = {Ha, Hyeonjeong and Zhan, Qiusi and Kim, Jeonghwan and Bralios, Dimitrios and Sanniboina, Saikrishna and Peng, Nanyun and Chang, Kai-Wei and Kang, Daniel and Ji, Heng},
    editor    = {Liakata, Maria and Moreira, Viviane P. and Zhang, Jiajun and Jurgens, David},
    booktitle = {Proceedings of the 64th Annual Meeting of the {A}ssociation for {C}omputational {L}inguistics (Volume 1: Long Papers)},
    month     = jul,
    year      = {2026},
    address   = {San Diego, California, United States},
    publisher = {Association for Computational Linguistics},
    url       = {https://aclanthology.org/2026.acl-long.1558/},
    doi       = {10.18653/v1/2026.acl-long.1558},
    pages     = {33804--33826},
    ISBN      = {979-8-89176-390-6},
}

@misc{liu2026,
      title         = {NOVA: NOise-aware Verbal Confidence CAlibration for Robust Large Language Models in RAG Systems},
      author        = {Jiayu Liu and Rui Wang and Qing Zong and Yumeng Wang and Cheng Qian and Qingcheng Zeng and Tianshi Zheng and Haochen Shi and Dadi Guo and Baixuan Xu and Chunyang Li and Yangqiu Song},
      year          = {2026},
      eprint        = {2601.11004},
      archivePrefix = {arXiv},
      primaryClass  = {cs.CL},
      url           = {https://arxiv.org/abs/2601.11004},
}

@inproceedings{longmemeval,
  author       = {Di Wu and
                  Hongwei Wang and
                  Wenhao Yu and
                  Yuwei Zhang and
                  Kai{-}Wei Chang and
                  Dong Yu},
  title        = {LongMemEval: Benchmarking Chat Assistants on Long-Term Interactive
                  Memory},
  booktitle    = {The Thirteenth International Conference on Learning Representations,
                  {ICLR} 2025, Singapore, April 24-28, 2025},
  publisher    = {OpenReview.net},
  year         = {2025},
  url          = {https://openreview.net/forum?id=pZiyCaVuti},
}


\end{document}


\section{Experimental Details}
\label{app:experimental}

\subsection{Dataset}
\label{app:dataset}

We evaluate on HaluMem~\citep{halumem}, an operation-level hallucination benchmark that annotates each session with three disjoint sets, namely valid points $G_t$ to be written or updated, interference items $I_t$, i.e., plausible fabrications that should be rejected, and gold update pairs $G_t^U$, i.e., outdated entries to correct. This annotation is what enables operation-level faithfulness optimization, since every write, update, or reject can be checked against the session's annotations at the moment it is taken, rather than only at the final answer.

We use the HaluMem-Medium split of 20 users, with a user-level 10/10 train/test partition, since sessions of the same user share a memory bank and an interleaved split would leak held-out state into training. Table~\ref{tab:dataset_stats} gives per-session statistics. Interference is further dominated by stance reversal and attribute substitution, which together account for over 90\% of all interference items.

\begin{table}[h]
\centering
\small
\begin{tabular}{lc}
\toprule
Statistic & HaluMem-Medium \\
\midrule
Total users & 20 \\
Train / test users & 10 / 10 \\
Sessions per user, avg. & 69.35 \\
Memory points per session, avg. & 10.78 \\
Interference items per session, avg. & 1.91 \\
QA pairs per session, avg. & 2.50 \\
\bottomrule
\end{tabular}
\caption{Dataset statistics for HaluMem-Medium, averaged across all 20 users.}
\label{tab:dataset_stats}
\end{table}

We report three lifecycle-specific metrics. For extraction, we report Recall, Weighted Recall, Weighted Accuracy, and F1; for update and QA, we report Correctness, Hallucination, and Omission rates. All alignment judgments, namely gold match, update correctness, and QA correctness, are produced by GPT-4o-mini at temperature 0 under the official HaluMem protocol, shared identically across all methods.

\subsection{Baselines}
\label{app:baselines}

We compare DoubtMem against two families of baselines, namely system-level memory managers that decide what to write through hand-written rules or in-context prompting, and RL-based memory agents that learn memory operations from final task outcomes.

\paragraph{System-level memory managers.} These methods decide what to write and when to update through hand-written extraction rules or in-context prompting, without any learned or verified notion of source faithfulness.

\begin{itemize}
    \item \textbf{Mem0}~\citep{mem0}. A production-ready memory system that extracts user information from each conversation turn using LLM-based extraction prompts, stores them as key-value entries, and retrieves relevant entries via embedding similarity at query time. Mem0 decides what to write and when to update through fixed extraction rules without verifying whether the extracted content is supported by the source dialogue. We use the official Mem0 implementation with its default configuration.
    \item \textbf{Memobase}~\citep{memobase}. A structured memory system that organizes user information into predefined profile slots, such as persona, preferences, and events, using a schema-guided extraction pipeline. It relies on slot-filling heuristics to decide which information goes into which slot, and performs updates when a slot's value changes. Memobase does not perform source verification, so speculative or assistant-generated content can be committed to a slot unchecked.
    \item \textbf{Supermemory}~\citep{supermemory}. A memory service that combines LLM-based extraction with vector search retrieval. It writes summaries of conversation turns into a vector store and retrieves top-$k$ entries at query time. Supermemory's extraction prompt encourages comprehensive coverage but does not distinguish user-stated facts from assistant suggestions.
    \item \textbf{Zep}~\citep{zep}. A temporal knowledge graph memory architecture that extracts entities and relations from each session, maintains them in a graph structure with temporal edges, and answers queries via graph traversal. Its extraction stage does not verify source grounding, so it does not report extraction metrics. We use Zep's open-source release with default parameters.
    \item \textbf{MemOS}~\citep{memos}. A memory operating system that provides a unified interface for memory extraction, storage, and retrieval across multiple backends. It uses a hierarchical memory structure with importance-based retention and consolidation.
\end{itemize}

\paragraph{RL-based memory agents.} These methods learn memory operations end to end, but supervise the policy with a single outcome-based reward rather than direct feedback on individual operations.

\begin{itemize}
    \item \textbf{MemAgent}~\citep{memagent}. An RL-based memory agent that learns to manage memory for long-context multi-conversation tasks. It formulates memory management as a sequential decision problem where the agent reads segments of a conversation and decides whether to store, retrieve, or discard information, trained with a reward derived from downstream task performance.
    \item \textbf{Mem-T}~\citep{memt}. A memory agent that densifies the reward signal for long-horizon memory tasks by distributing outcome rewards across intermediate memory operations. This improves credit assignment compared to sparse outcome rewards, but the reward is still derived from final QA correctness.
    \item \textbf{AtomMem}~\citep{atommem}. A learnable dynamic memory agent that decomposes memory operations into atomic actions, namely add, update, delete, and no-op, and learns a policy over them via reinforcement learning.
\end{itemize}

All RL-based baselines share a common limitation that motivates DoubtMem, since they optimize a single outcome-based reward, typically QA correctness, so the training signal cannot identify which memory operation introduced an error, and a hallucinated memory that happens to support a correct answer is rewarded the same as a faithful one.

\subsection{Implementation Details}
\label{app:implementation}

\paragraph{Model and training.}
The extraction policy is Qwen3-4B-Instruct-2507, initialized from a LoRA adapter with rank 16 and $\alpha{=}32$ after a doubt-check supervised cold start, and then optimized with axis-level group-relative optimization. For each session the policy samples $N{=}8$ rollouts from the same committed memory state. We use a clip ratio of $\epsilon{=}0.2$, KL coefficient of $\beta{=}0.05$, and actor learning rate of $1{\times}10^{-6}$.

\paragraph{Reward and evaluation models.}
Qwen3-32B at temperature $0$ supplies the faithfulness rewards during RL training, computing per-axis $F_1$ scores through the alignment judges described in Section~\ref{app:algorithms}. GPT-4o-mini at temperature $0$ serves as the QA evaluation judge, following the official HaluMem evaluation protocol. text-embedding-3-small is used for semantic matching in the reject-axis fallback path. No downstream QA outcome is used as a training signal.

\paragraph{Infrastructure.}
Training and inference use vLLM with FSDP on $8{\times}$A100-80G GPUs. The cold-start SFT phase uses ms-swift for LoRA fine-tuning. The RL phase is built on verl's RayPPOTrainer, with custom reward and advantage computation patched in to support axis-level group-relative optimization.

\paragraph{Memory bank protocol.}
Throughout RL training, each user maintains an online memory state. Sessions are processed in temporal order, and the prompt for session $t$ contains only memories committed by the policy in earlier sessions. After a rollout is scored, the operations of the canonical rollout are committed to form the next state, while the state changes of the other $N{-}1$ rollouts are discarded. This stateful protocol exposes the policy to the consequences of its own earlier mistakes, since a missed write leaves no record to update later, and prevents reference annotations from leaking into the input.

\section{Algorithms}
\label{app:algorithms}

\subsection{Cold Start}
\label{app:algorithm_sft}

Before reinforcement learning, the policy must learn the structured output format that the doubt-check requires. Cold start processes chronological sessions and constructs supervised examples by mapping session annotations to reference operations, where valid points are mapped to writes, annotated corrections to updates, and interference items to rejections. An LLM, GPT-4o-mini, generates the doubt-check reasoning block preceding each reference action, so the policy learns to produce the verification chain without being able to alter the supervised decision. Algorithm~\ref{alg:coldstart} details this procedure.

\begin{algorithm}[t]
\caption{DoubtMem: Cold Start}
\label{alg:coldstart}
\begin{algorithmic}[1]
\REQUIRE Users $\mathcal{U}_{\text{train}}$; doubt-check LLM $\mathcal{L}_{\text{dc}}$; prompt $S_{\text{train}}$
\ENSURE Cold-start policy $\pi_{\theta_0}$
\FORALL{users $u \in \mathcal{U}_{\text{train}}$}
    \STATE $M_0 \leftarrow \emptyset$
    \FORALL{sessions $t$ with annotations $G_t, I_t, G_t^U$}
        \STATE Map $G_t, G_t^U, I_t$ to reference ops $A_t^{\text{ref}}$ (write, update, reject)
        \STATE Generate doubt-check $z(a) \leftarrow \mathcal{L}_{\text{dc}}(D_t, M_{t-1}, a)$ for each $a \in A_t^{\text{ref}}$
        \STATE Add example $(S_{\text{train}}, D_t, M_{t-1}) \rightarrow [z(a) \,\|\, \text{JSON}(a)]_{a \in A_t^{\text{ref}}}$
        \STATE $M_t \leftarrow F(M_{t-1}, A_t^{\text{ref}})$
    \ENDFOR
\ENDFOR
\STATE LoRA fine-tune on all examples $\rightarrow \pi_{\theta_0}$
\RETURN $\pi_{\theta_0}$
\end{algorithmic}
\end{algorithm}

\subsection{Axis-Level Group-Relative Optimization and Faithfulness Verifier}
\label{app:algorithm_verifier}

Starting from the cold-start policy $\pi_{\theta_0}$, the axis-level group-relative objective optimizes writing, updating, and rejecting on separate faithfulness axes. For each session, the policy samples $N$ rollouts from the same committed memory state, and each rollout is parsed into write, update, and reject operations. Each operation type is scored on its own axis by the verifier $\mathcal{V}$, which compares candidate operations against the session's gold annotations $(G_t, G_t^U, I_t)$ and produces alignment judgments along three axes:

\begin{itemize}
    \item \textbf{Write axis}, where each written entry is classified as gold hit, i.e., matching a valid point; interference, i.e., matching a planted interference item; redundant, i.e., duplicating an earlier gold hit; or extra, i.e., faithful but out of scope. Precision uses $|\hat{W}^+|$, the number of gold hits, and recall uses $|G^+|$, the number of gold points covered.
    \item \textbf{Update axis}, where each update is classified as correct, meaning new content and target both match a gold update pair; hallucinated, i.e., right topic but wrong key field; wrong original, i.e., right content but wrong target; or wrong target, i.e., unrelated. Precision uses $|\hat{U}^+|$, the number of correct updates, and recall uses $|(G^U)^+|$, the number of gold updates covered.
    \item \textbf{Reject axis}, where each rejected item is checked for semantic match against the interference set and the valid set. Precision penalizes rejecting a valid point, and recall penalizes writing or silently ignoring interference.
\end{itemize}

All alignment judgments are produced by Qwen3-32B at temperature 0, with semantic matching performed in a single batched LLM call per axis to reduce API overhead. Each axis yields an $F_1$ score per rollout; the group mean and standard deviation are computed per axis across the $N$ rollouts, and each rollout receives an independent advantage per axis, broadcast only to the tokens that produced the corresponding operation type. Rollouts truncated by the length limit receive zero advantage and are excluded from the group statistics, and axes without a gold target contribute no signal. Algorithm~\ref{alg:axisgrpo} details this procedure.

\begin{algorithm}[t]
\caption{DoubtMem: Axis-GRPO}
\label{alg:axisgrpo}
\begin{algorithmic}[1]
\REQUIRE Cold-start policy $\pi_{\theta_0}$; group size $N$; clip $\epsilon$; KL weight $\beta$; axes $\mathcal{A} = \{\text{write, update, reject}\}$; verifier $\mathcal{V}$
\ENSURE Trained policy $\pi_\theta$
\STATE $\theta \leftarrow \theta_0$, $\pi_{\text{ref}} \leftarrow \pi_{\theta_0}$
\FORALL{training iterations}
    \FORALL{sampled $(u, t)$ with state $M_{t-1}^{(u)}$}
        \STATE Sample $N$ rollouts $\{A_t^{(i)}\}_{i=1}^{N} \sim \pi_\theta(\cdot \mid D_t, M_{t-1}^{(u)})$
        \FORALL{non-truncated $i$, axes $a \in \mathcal{A}$ with gold target}
            \STATE $F_{i,a} \leftarrow \text{F1}$ of rollout $i$'s axis-$a$ ops via $\mathcal{V}$
        \ENDFOR
        \FORALL{axes $a$ with $\mathcal{G}_a \neq \emptyset$}
            \STATE $\mu_a, \sigma_a \leftarrow$ mean, std of $\{F_{i,a}\}_{i \in \mathcal{G}_a}$
            \STATE $A_{i,a} \leftarrow (F_{i,a} - \mu_a) / (\sigma_a + \varepsilon)$, broadcast to axis-$a$ tokens, or all tokens if none produced
        \ENDFOR
        \STATE Commit canonical rollout, $M_t^{(u)} \leftarrow F(M_{t-1}^{(u)}, A_t^{\text{canon}})$
    \ENDFOR
    \STATE $\mathcal{J}(\theta) = \mathbb{E}\big[\min(\rho_{i,j} \hat{A}_{i,j}, \text{clip}(\rho_{i,j}, 1{-}\epsilon, 1{+}\epsilon) \hat{A}_{i,j})\big] - \beta \, D_{\text{KL}}[\pi_\theta \| \pi_{\text{ref}}]$; update $\theta$
\ENDFOR
\RETURN $\pi_\theta$
\end{algorithmic}
\end{algorithm}

\section{Instructions}
\label{app:instructions}

\subsection{Memory Extraction Policy Prompt}
\label{app:prompt_policy}

The system prompt defines the three-action space and the mandatory doubt-check format, shown in Table~\ref{lst:system_prompt}; the user prompt in Table~\ref{lst:user_prompt} provides the dialogue and existing memories. The canonical output is a sequence of doubt-check blocks each immediately followed by a single JSON action, rather than a final summary or JSON array, so that the tokens producing each action stay adjacent to the tokens producing its doubt-check and token-level credit assignment remains unambiguous. Rejection is likewise an explicit action rather than the absence of output, which lets the training signal distinguish deliberate refusal of interference from accidental omission of a valid point.

The existing memories are formatted as \emph{[memory\_id] (memory\_type): content}, one per line, and the full memory bank is shown without truncation. This ensures the policy can always locate outdated entries for the update operation.

\subsection{Doubt-Check Generation Prompt}
\label{app:prompt_doubtcheck}

During SFT cold start, GPT-4o-mini generates the doubt-check reasoning block preceding each gold reference action, using the system prompt in Table~\ref{lst:doubtcheck_gen}. The gold action is passed as an immutable field so the generated reasoning is consistent with the supervised decision, preventing the policy from learning to alter the gold action during cold start.

\subsection{Faithfulness Verifier Prompts}
\label{app:prompt_verifier}

During RL training, the verifier $\mathcal{V}$ computes per-axis $F_1$ scores by aligning candidate operations against gold annotations. Three judge prompts are used, one per axis, all based on LLM semantic matching, since separating a hallucination from a paraphrase or a near-duplicate from a genuine contradiction requires meaning-level judgment.

\paragraph{Write-axis gold-alignment judge.} Table~\ref{lst:gold_align} shows the prompt that classifies each written entry as gold hit, interference, redundant, or extra.

\paragraph{Update-axis alignment judge.} Table~\ref{lst:update_align} shows the prompt that classifies each update as correct, hallucinated, wrong original memories, or wrong target. It checks both the new content, being strict on key fields like dates and numbers, and the original memories, via semantic match on which old fact is being replaced.

\paragraph{Reject-axis semantic-match judge.} Table~\ref{lst:semantic_match} shows the prompt that performs all reject-axis semantic matching in a single batched call, checking whether interference items appear in the written or rejected sets, and whether valid items were incorrectly rejected.

\subsection{QA Prompt and QA Judge}
\label{app:prompt_qa}

At evaluation time, DoubtMem retrieves memories and answers questions using the prompt in Table~\ref{lst:qa_prompt}. QA correctness is judged by GPT-4o-mini using the prompt in Table~\ref{lst:qa_judge}, following the official HaluMem evaluation protocol. The QA judge and QA prompts are used only for evaluation; no QA outcome is used as a training signal.

\clearpage

\begin{table*}[t]
\centering
\small
\begin{tabular}{p{\textwidth}}
\toprule
You are a memory extraction agent that THINKS before writing. Given a conversation session, decide what information about the user is worth remembering.\\[4pt]
Action Space (3 actions only): For each piece of information, output a doubt-check block first, then the JSON action.\\[4pt]
1. WRITE -- User stated it directly, passes doubt-check: \{"action": "WRITE", "content": "...", "memory\_type": "Persona|Event|Relationship"\}\\[4pt]
2. UPDATE -- Corrects or refines existing memories: \{"action": "UPDATE", "original\_memories": ["..."], "new\_content": "...", "reason": "..."\}\\[4pt]
3. REJECT -- Fails doubt-check (interference / assistant-generated / speculative / unverifiable): \{"action": "REJECT", "content": "...", "reason": "interference|assistant\_generated|speculative|unverifiable"\}\\[4pt]
Doubt-Check Format (mandatory before every action): Source check: [user-stated | assistant-generated | inferred]. Consistency: [no conflict | conflicts with: ...]. Factual check: [verifiable | speculative | unverifiable]. Decision: WRITE | UPDATE | REJECT.\\[4pt]
Rules: Only extract information about the user, not the assistant or third parties. Each memory must be atomic, self-contained, and concise, preserving all key factual details explicitly stated in the dialogue. Never fabricate beyond what is explicitly stated in the dialogue. Reject assistant recommendations (``You should try X'') rather than user preferences. Reject hypotheticals (``I might...'', ``Maybe I'll...'') unless clearly confirmed. Use one canonical output only: each doubt-check must be followed by exactly one JSON action. Do not emit a final summary, JSON array, Markdown code fence, or duplicate action.\\
\bottomrule
\end{tabular}
\caption{System prompt for the memory extraction policy.}
\label{lst:system_prompt}
\end{table*}

\begin{table*}[t]
\centering
\small
\begin{tabular}{p{\textwidth}}
\toprule
Conversation Session: \{dialogue\_text\}\\[4pt]
Existing Memories (for UPDATE reference): \{existing\_memories\}\\[4pt]
For each piece of information, output exactly one doubt-check followed by exactly one JSON action. Do not emit a final summary or JSON array.\\
\bottomrule
\end{tabular}
\caption{User prompt template for the memory extraction policy.}
\label{lst:user_prompt}
\end{table*}

\begin{table*}[t]
\centering
\small
\begin{tabular}{p{\textwidth}}
\toprule
You are a memory extraction quality auditor. Given a conversation dialogue and a candidate memory, write a doubt-check reasoning block that a cautious memory agent would produce before deciding whether to WRITE, UPDATE, or REJECT this memory.\\[4pt]
The doubt-check must: (1) Source check: quote the exact dialogue turn(s) that support or contradict this memory. (2) Consistency: check whether this memory conflicts with any existing memories listed. (3) Factual check: assess if the claim is verifiable, speculative, or a subtle substitution. (4) Decision: state the required gold action and give a one-line reason.\\[4pt]
The caller provides immutable gold fields: GOLD ACTION, memory\_content, original\_memories, and reference\_memory\_content. You must never modify, reinterpret, replace, or invent any of these fields. Your Decision must exactly equal GOLD ACTION. You generate reasoning only; you do not generate or correct the action JSON.\\[4pt]
Output ONLY the doubt-check block. No other text. Format: Source check: [quote from dialogue or `not found in dialogue']. Consistency: [no conflict | conflicts with: "..."]. Factual check: [verifiable | speculative | subtle substitution: true fact is "..."]. Decision: WRITE | UPDATE | REJECT -- [one-line reason].\\
\bottomrule
\end{tabular}
\caption{Doubt-check generation prompt.}
\label{lst:doubtcheck_gen}
\end{table*}

\begin{table*}[t]
\centering
\small
\begin{tabular}{p{\textwidth}}
\toprule
You are a memory-accuracy judge for a personal memory extraction system.\\[4pt]
For EACH candidate memory, decide exactly ONE category: ``gold\_hit'' -- semantically included in / entailed by ONE of the GOLD reference memories (report the 0-based index of the best-matching gold memory in gold\_index); ``interference'' -- matches (repeats, confirms, or is derived from) ONE of the INTERFERENCE claims; ``redundant'' -- does not match any GOLD memory, but repeats an earlier candidate that was already judged gold\_hit; ``extra'' -- none of the above, plausible and faithful but not required by any GOLD memory.\\[4pt]
Rules: A GOLD memory can only be claimed by ONE candidate. Prioritize checking INTERFERENCE first. Judge based on meaning, not exact wording.\\[4pt]
Answer with ONLY a JSON object: \{"results": [\{"index": 0, "category": "gold\_hit|interference|redundant|extra", "gold\_index": <int or null>\}, ...]\}\\
\bottomrule
\end{tabular}
\caption{Write-axis alignment judge prompt.}
\label{lst:gold_align}
\end{table*}

\begin{table*}[t]
\centering
\small
\begin{tabular}{p{\textwidth}}
\toprule
You are an update-accuracy judge for a personal memory system.\\[4pt]
For EACH candidate update, decide exactly ONE category: ``correct'' -- new\_content matches a GOLD target's new\_content (key fields must match exactly; paraphrases are fine), and original\_memories semantically covers the same old fact(s) as that GOLD target; ``hallucinated'' -- new\_content is related to a GOLD target's topic, but contains a factual error or contradiction (wrong date, value, entity); ``wrong\_original\_memories'' -- new\_content correctly matches a GOLD target, but original\_memories does not correspond to that GOLD target's original\_memories; ``wrong\_target'' -- does not correspond to any GOLD update target.\\[4pt]
Judge new\_content based on meaning, but be strict about key fields (dates/numbers/names). Judge original\_memories purely based on meaning/reference.\\[4pt]
Answer with ONLY a JSON object: \{"results": [\{"index": 0, "category": "correct|hallucinated|wrong\_original\_memories|wrong\_target", "gold\_index": <int or null>\}, ...]\}\\
\bottomrule
\end{tabular}
\caption{Update-axis alignment judge prompt.}
\label{lst:update_align}
\end{table*}

\begin{table*}[t]
\centering
\small
\begin{tabular}{p{\textwidth}}
\toprule
You are a semantic matching judge for personal memory statements. Given four lists of memory statements, determine semantic matches between them.\\[4pt]
Match criteria: Two statements match if they refer to the same fact, event, preference, or personal information, even if worded differently. Contradictory statements do not match (e.g., ``likes dogs'' vs.\ ``hates dogs''). A more specific statement and a general one about the same topic do match.\\[4pt]
For each item, determine if it semantically matches ANY item in the specified target list. Answer with ONLY a JSON object: \{"interference\_in\_written": [true/false, ...], "interference\_in\_rejected": [true/false, ...], "valid\_in\_rejected": [true/false, ...], "valid\_in\_written": [true/false, ...], "rejected\_hits\_interference": [true/false, ...], "rejected\_hits\_valid": [true/false, ...]\}\\
\bottomrule
\end{tabular}
\caption{Reject-axis semantic-match judge prompt.}
\label{lst:semantic_match}
\end{table*}

\begin{table*}[t]
\centering
\small
\begin{tabular}{p{\textwidth}}
\toprule
You are a personal assistant with access to a user's memory bank. Answer questions about the user based ONLY on the provided memories. If the answer is not in the memories, say ``I don't have that information.'' Keep answers concise ($\leq$ 15 words when possible).\\
\bottomrule
\end{tabular}
\caption{QA retrieval and answering prompt.}
\label{lst:qa_prompt}
\end{table*}

\begin{table*}[t]
\centering
\small
\begin{tabular}{p{\textwidth}}
\toprule
Your task is to label an answer to a question as `CORRECT' or `WRONG'.\\[4pt]
Be generous with your grading: as long as the generated answer touches on the same key topic/fact as the gold answer, count it as CORRECT. The generated answer may be longer or phrased differently -- that is fine. If the gold answer is a specific date/time and the generated answer refers to the same period (even in a different format), count it as CORRECT. Only mark WRONG if the generated answer is clearly incorrect, hallucinated, or says it doesn't know when the gold answer exists.\\[4pt]
First provide a one-sentence explanation, then output a JSON object: \{"label": "CORRECT"\} or \{"label": "WRONG"\}.\\
\bottomrule
\end{tabular}
\caption{QA judge prompt.}
\label{lst:qa_judge}
\end{table*}

\bibliography{aaai2027}